\documentclass[10pt,twocolumn,letterpaper]{article}
\usepackage[T1]{fontenc}
\usepackage[pagenumbers]{cvpr}      %
\expandafter\def\csname ver@everyshi.sty\endcsname{2001/05/15}

\usepackage{cuted}
\usepackage{caption}
\usepackage{booktabs}
\usepackage{tabularx}
\usepackage{placeins}
\usepackage{multirow}
\usepackage{amssymb}
\usepackage{pifont}
\usepackage{xspace}
\usepackage{colortbl}
\usepackage{enumitem}
\usepackage{algorithm}
\usepackage[noend]{algpseudocode}
\usepackage{amsthm}
\newtheorem{proposition}{Proposition}

\newsavebox{\starteaserbox}
\newcommand{\method}{STAR\xspace}
\newcommand{\sid}{SID\xspace}
\newcommand{\sdar}{SDAR\xspace}
\newcommand{\sg}{\operatorname{sg}}

\definecolor{cvprblue}{rgb}{0.21,0.49,0.74}
\definecolor{pairblue}{RGB}{231,239,248}
\definecolor{groupgray}{RGB}{242,242,242}
\definecolor{starblue}{RGB}{24,90,168}

\usepackage[pagebackref,breaklinks,colorlinks,hypertexnames=false,allcolors=cvprblue]{hyperref}

\def\confName{CVPR}
\def\confYear{2027}

\title{STAR: Stratified Invariance and Action Refinement\\Empower Tiny Policies to Rival Billion-Parameter VLAs}

\author{Yukun Zuo\textsuperscript{1,2}\quad Xinyuan Yuan\textsuperscript{1}\quad Wandong Zhang\textsuperscript{1}\quad Kailun Yang\textsuperscript{1}\quad Zhao Chen\textsuperscript{1}\quad Jie Fu\textsuperscript{3}\\
\textsuperscript{1}Hunan University\quad\textsuperscript{2}Research Institute of Hunan University In Chongqing\\
\textsuperscript{3}Nanjing University of Posts and Telecommunications\\
{\normalsize\href{https://hnu-zlab.github.io/STAR/}{\textcolor[rgb]{0,0,0.8}{{\fontencoding{OT1}\fontfamily{cmtt}\selectfont https://hnu-zlab.github.io/STAR/}}}}}

\begin{document}
\raggedbottom
\renewcommand{\topfraction}{0.95}
\renewcommand{\dbltopfraction}{0.95}
\renewcommand{\textfraction}{0.05}
\renewcommand{\floatpagefraction}{0.85}
\renewcommand{\dblfloatpagefraction}{0.85}
\maketitle

\begin{strip}
\centering
\vspace{-7mm}\vspace{-21.3325bp}\vspace{-14pt}
\sbox{\starteaserbox}{\includegraphics[width=\linewidth]{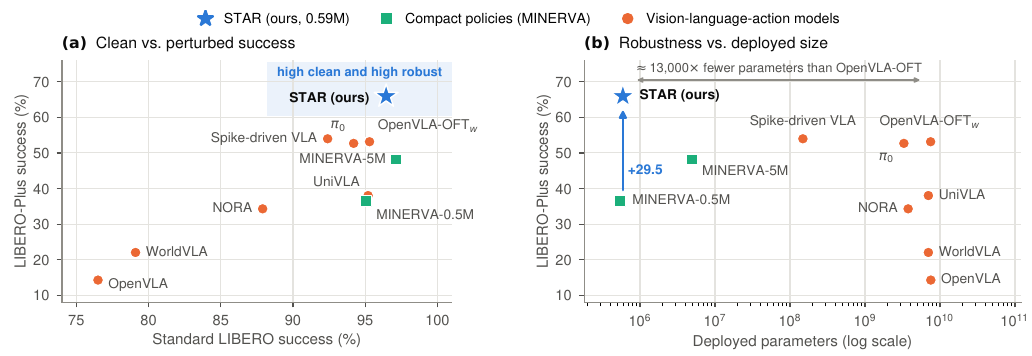}}
\raisebox{0pt}[\ht\starteaserbox][\dp\starteaserbox]{%
\includegraphics[width=\linewidth,trim=0 0 0 3bp,clip]{figures/teaser.pdf}}
\vspace{-5mm}
\captionsetup{hypcap=false}
\captionof{figure}{\textbf{VLA-level robustness with nearly $13{,}000\times$ fewer parameters.}
\textbf{(a)}~\method retains high clean success while matching the perturbed success of billion-parameter VLAs.
\textbf{(b)}~Trained from scratch on clean demonstrations alone, the 0.59M-parameter \method reaches 65.95\% on LIBERO-Plus, 29.50 points above MINERVA-0.5M. Representative models are shown; \cref{tab:sota} gives the full comparison.}
\label{fig:teaser}
\vspace{1mm}
\end{strip}

\begin{abstract}
Billion-parameter vision-language-action (VLA) models demand server GPUs yet degrade under visual shifts, while sub-million-parameter policies fail under appearance changes despite distillation, and augmentation leaves intra-group collapse and action drift unresolved.
We present \method (STratified invariance and Action Refinement), learning robustness from clean demonstrations alone by using each clean view to teach its online-corrupted copy.
Stratified Invariance Distillation (\sid) aligns clean and corrupted pre-fusion features with task--camera-stratified variance and covariance penalties to prevent collapse.
Self-Distilled Action Refinement (\sdar) refines action chunks through cross-attention over unpooled spatial maps and distills stop-gradient clean actions into corrupted ones before and after refinement.
Trained from scratch on LIBERO, \method-0.5M (0.59M, 4.28\,ms) reaches 96.45\% clean and 65.95\% LIBERO-Plus success, beating MINERVA-0.5M by 29.50 points and every unified 7B VLA on Plus, while \method-5M (4.96M) reaches 97.80\% clean and 66.88\% perturbed success, surpassing four-checkpoint RL-tuned RIPT-VLA.
\end{abstract}

\section{Introduction}
\label{sec:intro}

Generalist manipulation requires policies that run in real time onboard while remaining reliable under unseen lighting, noise, viewpoint, and layout shifts.
Prevailing vision-language-action (VLA) models fine-tune billion-parameter vision-language backbones on robot trajectories~\cite{rt2,octo,openvla,pi0,pi05}, assuming zero-shot robustness demands web pretraining and massive scale.
Yet multi-billion-parameter footprints tie inference to server GPUs and still degrade under systematic perturbations~\cite{liberoplus,liberopro}.
Conversely, sub-million-parameter policies match VLAs on clean scenes at millisecond latency, but collapse once appearance shifts---even when distilled offline from larger teachers~\cite{minerva} (\cref{fig:teaser}), as fixed studio lighting and textures induce shortcuts.
This raises a central question: \emph{does zero-shot robustness require billion-parameter pretraining, or can a tiny policy trained from scratch on clean demonstrations rival foundation VLAs?}

Exposing a compact policy to online appearance corruptions during behavior cloning (BC)~\cite{domainrand,drq,robomimic} yields an initial gain, yet falls short because clean and corrupted views regress demonstrations independently, leaving cross-view discrepancies unpenalized.
Enforcing cross-view consistency along a conditioned pipeline---where a task- and camera-conditioned encoder pools multi-view images before decoding an action chunk---confronts two bottlenecks.
First, self-supervised regularizers~\cite{simclr,barlow,vicreg} prevent collapse via negatives or variance pooled over the mixed batch; once the encoder receives task and camera inputs, inter-group identity differences alone satisfy batch variance, letting features collapse within each task and camera where continuous states reside.
Second, spatial pooling discards fine object--gripper geometry needed to fix subtle misalignments, while unpenalized deviations between clean and degraded predictions compound into closed-loop action drift.

To overcome both bottlenecks without external teachers, each clean frame should act as an online \emph{privileged teacher} for its state-preserving corrupted counterpart inside one tiny policy.
For representations, diversity should not be evaluated over a mixed batch where conditioning identities mask collapse; instead, variance and decorrelation should hold within each task and camera context, where only scene-state variations sustain spread.
Notably, task and camera indices are already consumed by the policy, adding neither annotations nor test-time cost.
For actions, degraded views should not regress demonstrations in a single pooled pass; instead, preliminary chunks should query unpooled spatial maps for residual correction, while detached clean predictions anchor corrupted ones before and after correction without degrading the clean branch.

Based on these principles, we present \textbf{\method} (\textbf{ST}ratified invariance and \textbf{A}ction \textbf{R}efinement), uniting \textbf{Stratified Invariance Distillation (\sid)} and \textbf{Self-Distilled Action Refinement (\sdar)}.
Guided by a covariance decomposition over conditioning groups, \sid aligns cross-view pre-fusion embeddings under variance and covariance penalties~\cite{vicreg} within each task--camera stratum rather than across the batch, preserving intra-task state geometry.
\sdar queries unpooled dual-camera spatial maps via a lightweight residual cross-attention refiner rather than decoding once from pooled features, asymmetrically distilling stop-gradient clean predictions into corrupted ones at both coarse and refined stages.
All modules train jointly in one phase, and auxiliary branches are discarded at test time.

Our main contributions are threefold:
\begin{itemize}[leftmargin=*,itemsep=0.5pt,topsep=1.5pt]
  \item We show that zero-shot manipulation robustness need not come from billion-parameter scale or external pretraining: online privileged self-distillation from clean demonstrations lets tiny policies rival foundation VLAs.
  \item We propose \method, coupling task--camera \sid, motivated by a covariance decomposition, to prevent intra-group collapse with two-stage spatial \sdar to suppress action drift.
  \item On LIBERO and LIBERO-Plus, \method-0.5M (0.59M, 4.28\,ms, $211\times$ faster than OpenVLA) reaches 96.45\% clean and 65.95\% perturbed success, beating every unified 7B VLA on LIBERO-Plus, while \method-5M (4.96M) achieves 97.80\% clean, 66.88\% perturbed, and 82.34\% average success, surpassing four-checkpoint RL-tuned RIPT-VLA.
\end{itemize}

\begin{figure*}[!t]
\centering
\includegraphics[width=\textwidth]{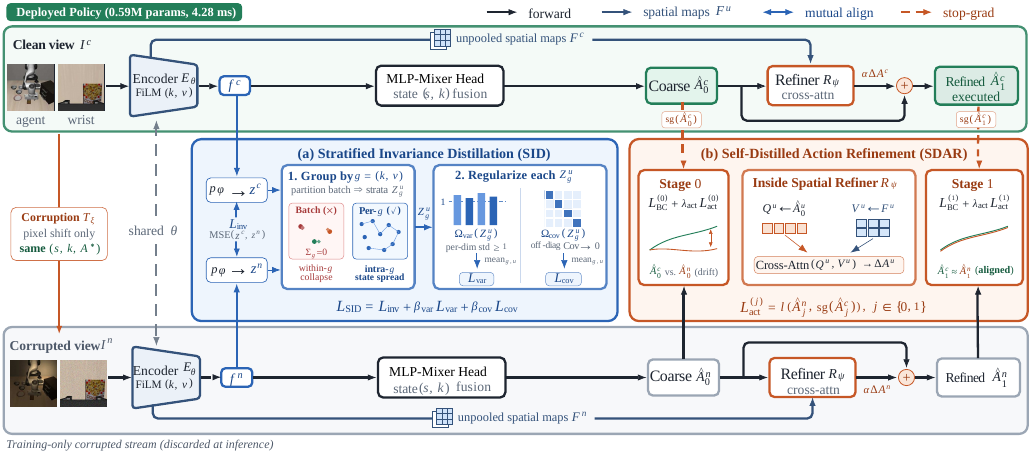}
\caption{\textbf{\method: privileged self-distillation inside one tiny policy.} Each clean demonstration view $I^c$ and its state-preserving corrupted counterpart $I^n$ share physical state $s$, task $k$, random crop, target chunk $A^*$, and network weights.
\textcolor[HTML]{2B64B5}{\textbf{(a) \sid}} projects pre-fusion features $f^u$ to $z^u$, aligns cross-view embeddings ($\mathcal{L}_{\mathrm{inv}}$), and partitions mini-batches into task--camera strata $Z_g^u$ ($g{=}(k,v)$) to average per-stratum variance ($\Omega_{\mathrm{var}}{\to}\mathcal{L}_{\mathrm{var}}$) and covariance ($\Omega_{\mathrm{cov}}{\to}\mathcal{L}_{\mathrm{cov}}$) penalties against within-group collapse.
\textcolor[HTML]{C65726}{\textbf{(b) \sdar}} decodes coarse chunks $\hat A_0^u$, queries unpooled spatial maps $F^u$ via a residual cross-attention refiner $R_\psi$ for $\hat A_1^u$, and distills stop-gradient clean predictions into corrupted ones ($\mathcal{L}_{\mathrm{act}}^{(j)}$) alongside demonstration losses ($\mathcal{L}_{\mathrm{BC}}^{(j)}$) at both stages.
Only the \textcolor[HTML]{155B3E}{\textbf{deployed policy}} (clean branch + refiner, 591,199 parameters) runs at test time; the corrupted stream and $p_\phi$ are training-only.}
\label{fig:framework}
\end{figure*}

\section{Related Work}
\label{sec:related}

\paragraph{Vision-language-action models.}
Generalist VLAs adapt multi-billion-parameter vision-language backbones to manipulation via autoregressive action tokens~\cite{rt2,nora,openvla,pi0fast}, continuous or diffusion action heads~\cite{oft,cogact,octo}, latent actions and world models~\cite{univla,worldvla}, or flow matching~\cite{pi0,pi05}.
Scale and web pretraining buy semantic generality, but at a price: the 7B and 3B models we profile need 15--31\,GB of GPU memory and 0.6--0.9\,s per control step (\cref{sec:supp-eff}), which rules out real-time onboard deployment.
To lower this cost, recent studies compress VLAs via compact language models~\cite{tinyvla,smolvla}, lightweight bridges~\cite{vlaadapter}, or spiking encoders~\cite{spikevla}, while another line returns to compact visuomotor networks~\cite{alvinn,levine2016end,robomimic,diffusionpolicy,act} and, with MINERVA~\cite{minerva}, progressively distills larger teachers into sub-million-parameter policies.
These small models are efficient and match large ones on clean scenes, yet compression and teacher distillation transfer in-distribution behavior rather than robustness: they lose most of their success once appearance shifts (\cref{sec:main}).
\method adds a lightweight refiner to MINERVA, yielding a 0.59M policy that rivals billion-parameter VLAs on perturbed scenes at 4.28\,ms per step, without external teachers or pretraining.

\paragraph{Generalization and robustness in VLAs.}
Recent evaluation suites~\cite{liberoplus,liberopro,robustvla,xie2024decomposing} show that foundation VLAs that look near-saturated on standard benchmarks degrade sharply under unseen lighting, noise, background, viewpoint, robot-state, and layout shifts, with LIBERO-Plus averages of the compared VLAs ranging from 14.27\% to 67.80\% (\cref{tab:sota}).
Existing remedies fall into three lines: preserving pre-finetuning VLM representations against SFT degradation~\cite{otter,dontblindvla} or grounding policies via visual traces and embodied chain-of-thought~\cite{tracevla,ecot}; mitigating camera and spatial shifts through 3D spatial encodings~\cite{spatialvla}, 3D projection alignment~\cite{bridgevla}, orthographic rendering~\cite{ogvla}, or camera-centric frames~\cite{ocvla}; and hardening large VLAs with worst-case optimization or RL post-training~\cite{robustvla,riptvla,srpo}.
These remedies require multi-billion-parameter backbones, calibrated 3D inputs, or costly rollouts. For tiny policies, augmentation~\cite{domainrand,rad,drq,augmix,soda,svea} fits perturbed views independently, while self-supervision~\cite{simclr,barlow,vicreg} prevents collapse using batch-pooled statistics. Intra-group collapse and action drift remain unresolved (\cref{sec:sid,sec:sdar}).
\method instead treats each clean view as a privileged teacher~\cite{vapnik2009lupi,lopezpaz2016unifying} for its corrupted copy, at no test-time cost.

\section{Method}
\label{sec:method}

\subsection{Problem Definition and Overview}
\label{sec:prelim}

Given a dataset of clean demonstrations $\mathcal{D}=\{(I_i,s_i,k_i,A_i^{*})\}_{i=1}^{N}$, we aim to train a compact policy from random initialization that generalizes zero-shot to unseen visual and physical perturbations without target-domain data or external foundation teachers.
Each sample provides agent-view and wrist-camera observations $I_i$ across two consecutive steps, stacked proprioceptive states $s_i$, a discrete task index $k_i$, and a ground-truth chunk $A_i^{*}\in\mathbb{R}^{H\times d_a}$ of $H$ normalized control commands with $d_a$ action dimensions.

We train the lightweight base policy $\pi_\theta$ of~\cite{minerva} from random initialization.
Its shared visual encoder $E_\theta$ is conditioned on task $k$ and camera $v\in\{\text{agent},\text{wrist}\}$ through FiLM~\cite{film}.
It produces per-image pooled features $f\in\mathbb{R}^{d_f}$ via spatial softmax~\cite{levine2016end} and latest-step unpooled maps $F\in\mathbb{R}^{2\times C_F\times H_F\times W_F}$ stacked over both cameras.
Pooled features across cameras and steps are fused with the encoded robot state $s$ to condition an action head predicting the preliminary chunk $\hat A_0$, giving $(\hat A_0,f,F)=\pi_\theta(I,s,k)$.
We use a masked, task-weighted $\ell_1$ loss $\ell(\cdot,\cdot)$ that excludes padded steps and upweights long-horizon tasks.
Following~\cite{minerva}, we also keep an auxiliary timestamp loss $\mathcal{L}_{\mathrm{aux}}$, which predicts the episode timestamp as an auxiliary progress-estimation task~\cite{unreal,progressmonitor}.

\begin{figure}[!t]
\centering
\setlength{\tabcolsep}{0.6pt}
\renewcommand{\arraystretch}{0.6}
\begin{tabular}{cccc}
\includegraphics[width=0.243\linewidth]{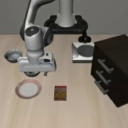} &
\includegraphics[width=0.243\linewidth]{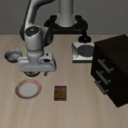} &
\includegraphics[width=0.243\linewidth]{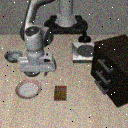} &
\includegraphics[width=0.243\linewidth]{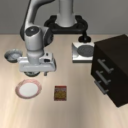} \\
\scriptsize\textbf{clean} & \scriptsize exposure & \scriptsize sensor noise & \scriptsize illumination \\[2pt]
\includegraphics[width=0.243\linewidth]{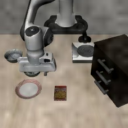} &
\includegraphics[width=0.243\linewidth]{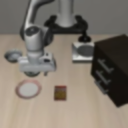} &
\includegraphics[width=0.243\linewidth]{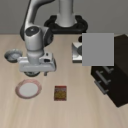} &
\includegraphics[width=0.243\linewidth]{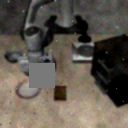} \\
\scriptsize texture & \scriptsize blur / digital & \scriptsize occlusion & \scriptsize mixture \\
\end{tabular}
\caption{\textbf{State-preserving appearance corruptions.} Seven online transformation families of $T_\xi$ applied at full strength to one LIBERO frame, perturbing pixel statistics while leaving scene geometry, robot state $s$, and expert action $A^*$ strictly unchanged.}
\label{fig:corruptions}
\end{figure}

To unlock privileged supervision~\cite{vapnik2009lupi,lopezpaz2016unifying} without external models, we synthesize a clean reference view and an online-corrupted counterpart for every training window:
\begin{equation}
I^c=C(I),\qquad I^n=T_\xi(I^c),
\label{eq:predictions}
\end{equation}
where $C$ applies a random crop shared by both views.
The corruption $T_\xi$, with random parameters $\xi$, draws from seven state-preserving appearance families (\cref{fig:corruptions}): exposure/contrast/gamma jitter, sensor noise, illumination gradients, procedural textures, blur/digital artifacts, local rectangular occlusion, or their composition, applied to both cameras or to one random camera.
Because $T_\xi$ changes pixel appearance only, $I^c$ and $I^n$ share $(s,k,A^*)$, while $I^c$ keeps the uncorrupted visual evidence.
Forwarding both views $u\in\{c,n\}$ through the same network (\cref{fig:framework}) and regressing each onto $A^*$ independently leaves two problems open: features can collapse within each task--camera group, and predictions on the two views can drift apart in closed loop.
\method closes the first with \sid (\cref{sec:sid}), which acts on the pre-fusion features $f^u$, and the second with \sdar (\cref{sec:sdar}), which refines the preliminary actions $\hat A_0^u$ into $\hat A_1^u$ using the spatial maps $F^u$.

\subsection{Stratified Invariance Distillation}
\label{sec:sid}
\label{sec:theory}

\sid makes the pre-fusion features $f^c$ and $f^n$ of the two views agree without letting them collapse.
It projects both to embeddings $z^u$, aligns the two views, and regularizes the variance and covariance of the embeddings within each task--camera group.

\paragraph{Mutual invariance.}
To strip incidental studio appearance from visual features before proprioceptive state $s$ is fused, a training-only MLP projector $p_\phi$ maps each camera and step feature $f^u$ to an embedding $z^u\in\mathbb{R}^{d_z}$, minimizing the cross-view alignment loss
\begin{equation}
\mathcal{L}_{\mathrm{inv}}=\operatorname{MSE}(z^c,z^n),
\label{eq:inv}
\end{equation}
where $z^c$ and $z^n$ stack projected embeddings across cameras and observation steps.
Alignment matches the same training window, camera, and observation step across views.
Grouping specifies the samples used to estimate variance and covariance, without aligning different scene states.
Gradients flow through both branches of \cref{eq:inv}: because $E_\theta$ is randomly initialized and has no ground-truth feature targets, the clean embedding is itself learned and may retain appearance details irrelevant to control, so the two views act as mutual teachers.
Aligning features before state fusion also prevents $s$ from supplying the embedding variance required below.

\paragraph{Intra-group collapse.}
Minimizing $\mathcal{L}_{\mathrm{inv}}$ alone admits constant solutions.
For a matrix $Z\in\mathbb{R}^{m\times d_z}$ whose $m$ rows are embeddings, VICReg~\cite{vicreg} counters collapse with a per-dimension variance hinge and an off-diagonal covariance penalty:
\begin{equation}
\begin{aligned}
\Omega_{\mathrm{var}}(Z)&=\tfrac1{d_z}\textstyle\sum_{e=1}^{d_z}\max\!\big(0,1-\sqrt{\operatorname{Var}(Z_{:,e})+\epsilon}\big),\\
\Omega_{\mathrm{cov}}(Z)&=\tfrac1{d_z}\textstyle\sum_{e\ne e'}\operatorname{Cov}(Z)_{ee'}^{2},
\end{aligned}
\label{eq:vc}
\end{equation}
where $e,e'$ index embedding dimensions and $\epsilon>0$ is a stability constant.
However, $E_\theta$ receives the task $k$ and camera $v$, so pooling $Z$ over the mixed batch creates a shortcut.
To expose it, we group samples by their conditioning tuple $g=(k,v)\in\mathcal{G}$.
Each group has mixture weight $\rho_g$, mean $\mu_g$, and within-group covariance $\Sigma_g$.
We call the failure this shortcut permits \emph{intra-group collapse}: features stay diverse across groups but constant within each.

\begin{proposition}
\label{prop:decomp}
Let $\bar\mu=\sum_{g\in\mathcal{G}}\rho_g\mu_g$ denote the global batch mean. The pooled batch covariance $\Sigma_{\mathcal B}$ decomposes as
\begin{equation}
\Sigma_{\mathcal B}=\underbrace{\textstyle\sum_{g\in\mathcal{G}}\rho_g\Sigma_g}_{\text{within-group state}}+\underbrace{\textstyle\sum_{g\in\mathcal{G}}\rho_g(\mu_g-\bar\mu)(\mu_g-\bar\mu)^{\top}}_{\text{between-group identity}}.
\label{eq:decomp}
\end{equation}
Consequently, a degenerate encoder $z(I,k,v)=\mu_{(k,v)}$ that ignores visual observations altogether achieves zero alignment loss ($\mathcal{L}_{\mathrm{inv}}{=}0$) and zero batch-level variance loss ($\Omega_{\mathrm{var}}(Z_{\mathcal B}){=}0$) whenever every diagonal entry of the between-group covariance is at least $1-\epsilon$, yet suffers the maximal within-group penalty $\Omega_{\mathrm{var}}(Z_g^u)=1-\sqrt{\epsilon}$ in every stratum $g$.
\end{proposition}
\begin{proof}
\Cref{eq:decomp} follows from the law of total covariance.
When $z(I,k,v)=\mu_{(k,v)}$, clean and corrupted views map to the identical vector $\mu_{(k,v)}$, giving $\mathcal{L}_{\mathrm{inv}}{=}0$ and $\Sigma_g{=}0$ for all $g\in\mathcal{G}$.
Thus $\operatorname{diag}(\Sigma_{\mathcal B})$ equals the between-group dispersion alone while all intra-group state variance vanishes.
\end{proof}

\paragraph{Stratified regularization.}
Because $E_\theta$ explicitly receives $(k,v)$ through FiLM, expressing $\mu_{(k,v)}$ is effortless, yet such collapsed features cannot distinguish approaching a handle from grasping it.
Motivated by \cref{prop:decomp}, we partition latest-step embeddings in each mini-batch by their conditioning tuple $g=(k,v)\in\mathcal{G}$ and regularize second-order statistics strictly within each stratum matrix $Z_g^u\in\mathbb{R}^{n_g\times d_z}$:
\begin{equation}
\begin{aligned}
\mathcal{L}_{\mathrm{var}}&=\tfrac1{2|\mathcal G|}\textstyle\sum_{g\in\mathcal G}\sum_{u\in\{c,n\}}\Omega_{\mathrm{var}}(Z_g^u),\\
\mathcal{L}_{\mathrm{cov}}&=\tfrac1{2|\mathcal G|}\textstyle\sum_{g\in\mathcal G}\sum_{u\in\{c,n\}}\Omega_{\mathrm{cov}}(Z_g^u),\\
\mathcal{L}_{\mathrm{SID}}&=\mathcal{L}_{\mathrm{inv}}+\beta_{\mathrm{var}}\,\mathcal{L}_{\mathrm{var}}+\beta_{\mathrm{cov}}\,\mathcal{L}_{\mathrm{cov}},
\end{aligned}
\label{eq:groupvic}
\end{equation}
where $n_g$ is the stratum size and $\beta_{\mathrm{var}},\beta_{\mathrm{cov}}$ balance anti-collapse regularization against cross-view alignment; we keep VICReg's operators but rebalance their coefficients.
Holding $(k,v)$ fixed inside each stratum removes the between-group shortcut at no annotation cost: only scene-state variation (object pose, gripper contact) can satisfy $\mathcal{L}_{\mathrm{var}}$, and opposite feature correlations of different groups can no longer cancel in $\mathcal{L}_{\mathrm{cov}}$.

\subsection{Self-Distilled Action Refinement}
\label{sec:sdar}

\sdar turns the single-pass action head into two stages and ties the actions of the corrupted view to those of the clean view.
It refines the preliminary chunk $\hat A_0^u$ into $\hat A_1^u$ by cross-attention over the spatial maps $F^u$, and distills stop-gradient clean predictions into corrupted ones at both stages.

\paragraph{Residual spatial refinement.}
Even with invariant pooled features $f^u$, spatial-softmax compression discards fine local geometry, so a single-pass prediction $\hat A_0^u$ cannot correct small misalignments caused by visual shifts.
We therefore refine $\hat A_0^u$ against the latest unpooled dual-camera spatial maps $F^u$ extracted during the same encoder pass:
\begin{equation}
\hat A_1^u=\hat A_0^u+\alpha\,\Delta A^u,\qquad \Delta A^u=R_\psi(\hat A_0^u,F^u),
\label{eq:refined}
\end{equation}
where $R_\psi$ is a single pre-norm cross-attention block~\cite{vaswani2017attention} and $\alpha$ scales its residual.
Specifically, the $H$ steps of $\hat A_0^u$ are linearly projected to width $d_r$ and summed with learned horizon embeddings, giving action queries $Q^u\in\mathbb{R}^{H\times d_r}$.
The $N_F$ spatial tokens of $F^u$ are projected to the same width and summed with fixed 2D sinusoidal positional encodings and learned camera embeddings, giving keys and values $V^u\in\mathbb{R}^{N_F\times d_r}$:
\begin{equation}
\begin{aligned}
X^u&=Q^u+\operatorname{MHA}(\operatorname{LN}(Q^u),\operatorname{LN}(V^u),\operatorname{LN}(V^u)),\\
Y^u&=X^u+\operatorname{FFN}(\operatorname{LN}(X^u)),\\
\Delta A^u&=\operatorname{LN}(Y^u)\,W_o+b_o,
\end{aligned}
\label{eq:refinerblock}
\end{equation}
where $\operatorname{MHA}$, $\operatorname{LN}$, and $\operatorname{FFN}$ denote multi-head attention, layer normalization, and a two-layer GELU network.
Each action query attends to both cameras, with positional and camera encodings preserving token identity.
One residual vector is predicted per horizon step, refining the entire chunk in parallel.
Zero-initializing $(W_o,b_o)$ ensures $\hat A_1^u{=}\hat A_0^u$ at step $0$ so $R_\psi$ smoothly acquires targeted spatial residuals, while keeping $\hat A_0^u$ and $F^u$ attached allows refinement gradients to sharpen both the spatial encoder and coarse head.

\begin{table*}[!t]
\caption{\textbf{Comparison with state-of-the-art VLAs and compact policies on LIBERO (`Std.') and LIBERO-Plus (`Plus', 8,493 non-language variants; \%).} Per-suite specialists use four checkpoints ($4{\times}$Params); unified policies use one model for all 40 tasks. Bold and underline mark the best and second best among unified policies. Compression$\uparrow$ is OpenVLA's 7.54B parameter count divided by the parameters per checkpoint. MINERVA (scratch) is trained without a teacher; subscripts $w$/$m$ denote the no-wrist/mixed-suite variants of~\cite{liberoplus}. External scores follow~\cite{liberoplus,spikevla}.}
\label{tab:sota}

\centering
\small
\setlength{\tabcolsep}{1.35pt}
\renewcommand{\arraystretch}{1.12}
\begin{tabularx}{\textwidth}{@{}llrr*{9}{>{\raggedleft\arraybackslash}X}@{}}
\toprule
& & & & \multicolumn{3}{c}{Appearance Shifts} & \multicolumn{3}{c}{Geometry \& State Shifts} & \multicolumn{3}{c}{Summary} \\
\cmidrule(lr){5-7}\cmidrule(lr){8-10}\cmidrule(lr){11-13}
Method & Regime & Params & \makebox[0pt][r]{\makebox[35.71bp][l]{\resizebox{46bp}{!}{Compression$\uparrow$}}} & Light & Noise & Backgr. & Camera & Robot & Layout & Std. & Plus & Avg. \\
\midrule
\rowcolor{groupgray}\multicolumn{13}{l}{\textit{Per-suite specialist models --- 4 separate checkpoints (trained individually per suite; $15.0\text{B}\text{--}30.2\text{B}$ total parameters)}} \\
OpenVLA~\cite{openvla} & Web VLM & $4{\times}7.54$B & $1.0\times$ & 8.10 & 15.20 & 34.80 & 0.80 & 3.50 & 28.50 & 76.50 & 14.27 & 45.39 \\
WorldVLA ($256^2$)~\cite{worldvla} & Web VLM & $4{\times}7.00$B & $1.1\times$ & 43.70 & 10.90 & 17.10 & 0.10 & 27.90 & 38.00 & 79.10 & 22.03 & 50.57 \\
NORA (Long)~\cite{nora} & Web VLM & $4{\times}3.76$B & $2.0\times$ & 45.70 & 12.80 & 58.60 & 2.20 & 37.00 & 62.10 & 87.90 & 34.30 & 61.10 \\
UniVLA~\cite{univla} & Web VLM & $4{\times}7.00$B & $1.1\times$ & 69.00 & 21.20 & 81.00 & 1.80 & 46.20 & 31.90 & 95.20 & 38.03 & 66.62 \\
OpenVLA-OFT$_w$~\cite{oft} & Web VLM & $4{\times}7.50$B & $1.0\times$ & 76.80 & 49.90 & 93.60 & 10.40 & 38.70 & 69.90 & 95.30 & 53.16 & 74.23 \\
RIPT-VLA~\cite{riptvla} & Web+RL & $4{\times}7.00$B & $1.1\times$ & 88.40 & 73.50 & 91.60 & 55.20 & 31.20 & 74.20 & 97.50 & 66.76 & 82.13 \\
OpenVLA-OFT~\cite{oft} & Web VLM & $4{\times}7.50$B & $1.0\times$ & 88.70 & 75.80 & 93.30 & 56.40 & 31.90 & 74.20 & 97.10 & 67.80 & 82.45 \\
\midrule
\rowcolor{groupgray}\multicolumn{13}{l}{\textit{Unified multi-suite policies --- 1 single model trained jointly across all 4 suites ($0.54\text{M}\text{--}7.50\text{B}$ parameters)}} \\
SmolVLA~\cite{smolvla} & Web VLM & 604.9M & $12.5\times$ & 68.83 & 25.73 & 47.21 & 25.83 & 21.55 & 51.61 & 66.55 & 38.15 & 52.35 \\
Spike-driven VLA~\cite{spikevla} & Pretrain & 148.6M & $50.7\times$ & 84.15 & 34.48 & 61.34 & 41.21 & 46.71 & 67.48 & 92.40 & 53.99 & 73.19 \\
$\pi_0$~\cite{pi0} & Web VLM & 3.30B & $2.3\times$ & 85.00 & 79.00 & \underline{81.40} & 13.80 & 6.00 & 68.90 & 94.20 & 52.70 & 73.45 \\
$\pi_0$-Fast~\cite{pi0fast} & Web VLM & 3.00B & $2.5\times$ & 73.20 & 74.40 & 73.20 & \textbf{65.10} & 21.60 & 68.80 & 85.50 & 61.69 & 73.60 \\
OpenVLA-OFT$_m$~\cite{oft} & Web VLM & 7.50B & $1.0\times$ & \textbf{92.70} & 78.60 & \textbf{91.00} & \underline{55.60} & 21.70 & 68.70 & \underline{97.60} & 65.57 & \underline{81.59} \\
\cmidrule(lr){1-13}
MINERVA-0.5M~\cite{minerva} & Distill & 0.54M & $13{,}960\times$ & 8.06 & 63.21 & 3.72 & 12.13 & 59.23 & 55.08 & 95.05 & 36.45 & 65.75 \\
MINERVA-5M~\cite{minerva} & Distill & 4.89M & $1{,}540\times$ & 9.46 & 72.14 & 6.13 & 39.21 & \textbf{66.77} & \underline{72.20} & 97.15 & 48.18 & 72.66 \\
MINERVA-0.5M (scratch) & Scratch & 0.55M & $13{,}830\times$ & 4.99 & 64.96 & 9.57 & 23.20 & 56.26 & 65.64 & 96.15 & 40.55 & 68.35 \\
MINERVA-5M (scratch) & Scratch & 4.89M & $1{,}540\times$ & 9.81 & 66.90 & 11.15 & 28.02 & 65.16 & 71.34 & 97.40 & 45.32 & 71.36 \\
\rowcolor{pairblue}\textbf{\method-0.5M (Ours)} & \textbf{Scratch} & \textbf{0.59M} & $\mathbf{12{,}750\times}$ & 88.97 & \textbf{85.13} & 29.55 & 48.59 & \underline{66.32} & 72.07 & 96.45 & \underline{65.95} & 81.20 \\
\rowcolor{pairblue}\textbf{\method-5M (Ours)} & \textbf{Scratch} & \textbf{4.96M} & $\mathbf{1{,}520\times}$ & \underline{90.11} & \underline{80.82} & 51.30 & 40.34 & \textbf{66.77} & \textbf{73.77} & \textbf{97.80} & \textbf{66.88} & \textbf{82.34} \\
\bottomrule
\end{tabularx}

\end{table*}

\paragraph{Asymmetric self-distillation.}
Supervising $\hat A_0^u$ and $\hat A_1^u$ against $A^*$ independently on each view still permits $\hat A_j^n$ to diverge from $\hat A_j^c$ along directions of equal demonstration error, and attending over corrupted spatial maps $F^n$ can reintroduce appearance drift at stage $j{=}1$.
At both stages $j\in\{0,1\}$, we therefore couple dual-view demonstration regression with asymmetric privileged action self-distillation:
\begin{align}
\mathcal{L}_{\mathrm{BC}}^{(j)}&=\tfrac12\big[\ell(\hat A_j^c,A^*)+\ell(\hat A_j^n,A^*)\big],\label{eq:bc}\\
\mathcal{L}_{\mathrm{act}}^{(j)}&=\ell\big(\hat A_j^n,\sg(\hat A_j^c)\big),\label{eq:act}
\end{align}
where $\sg(\cdot)$ is the stop-gradient operator.
Detachment applies only inside $\mathcal{L}_{\mathrm{act}}^{(j)}$. Clean predictions still receive demonstration-loss gradients at both stages and are recomputed from the current shared weights at every update.
Unlike the symmetric feature alignment of \cref{eq:inv}, action distillation is asymmetric: because demonstrations $A^*$ already anchor the clean branch and $I^n$, a corrupted copy of $I^c$, carries no more information about the scene than $I^c$, detaching $\hat A_j^c$ keeps the degraded view from pulling the clean prediction off target, while shared weights $(\theta,\psi)$ continually strengthen the teacher.
Applying \cref{eq:act} at stage $0$ stabilizes action queries entering $R_\psi$, and applying it again at stage $1$ encourages the cross-attention to output invariant corrections, yielding
\begin{equation}
\begin{aligned}
\mathcal{L}_{\mathrm{SDAR}}={}&\mathcal{L}_{\mathrm{BC}}^{(0)}+\lambda_{\mathrm{act}}\mathcal{L}_{\mathrm{act}}^{(0)}\\
&+\lambda_{\mathrm{ref}}\big[\mathcal{L}_{\mathrm{BC}}^{(1)}+\lambda_{\mathrm{act}}\mathcal{L}_{\mathrm{act}}^{(1)}\big],
\end{aligned}
\label{eq:saal}
\end{equation}
where $\lambda_{\mathrm{act}}$ weights privileged consistency and $\lambda_{\mathrm{ref}}$ emphasizes the deployed refined stage.

\subsection{Joint Optimization}
\label{sec:objective}

All parameters $(\theta,\psi,\phi)$ are optimized end-to-end in one backward pass per update (\cref{alg:pvrt}) under
\begin{equation}
\mathcal{L}=\lambda_{\mathrm{SID}}\mathcal{L}_{\mathrm{SID}}+\mathcal{L}_{\mathrm{SDAR}}+\mathcal{L}_{\mathrm{aux}},
\label{eq:full}
\end{equation}
where $\lambda_{\mathrm{SID}}$ scales stratified invariance (\cref{eq:groupvic}) and $\mathcal{L}_{\mathrm{aux}}$ averages the timestamp loss of~\cite{minerva} across both views, requiring no multi-stage pretraining or separate fine-tuning phase.

\begin{algorithm}[!t]
\caption{One \method Training Update}
\label{alg:pvrt}
\small
\begin{algorithmic}[1]
\Require Mini-batch $(I,s,k,A^*)$, parameters $(\theta,\psi,\phi)$
\State $I^c\gets C(I)$;\quad $I^n\gets T_\xi(I^c)$ \Comment{Clean \& corrupted views, \cref{eq:predictions}}
\For{$u\in\{c,n\}$}
  \State $(\hat A_0^u,f^u,F^u)\gets\pi_\theta(I^u,s,k)$
  \State $z^u\gets p_\phi(f^u)$
  \State $\hat A_1^u\gets\hat A_0^u+\alpha R_\psi(\hat A_0^u,F^u)$ \Comment{Spatial refiner, \cref{eq:refined}}
\EndFor
\State Compute $\mathcal{L}_{\mathrm{SID}}$ within $(k,v)$ strata \Comment{\Cref{eq:inv,eq:groupvic}}
\State Compute $\mathcal{L}_{\mathrm{SDAR}}$ across stages $j\in\{0,1\}$ \Comment{\Cref{eq:bc,eq:act,eq:saal}}
\State $\mathcal{L}\gets\lambda_{\mathrm{SID}}\mathcal{L}_{\mathrm{SID}}+\mathcal{L}_{\mathrm{SDAR}}+\mathcal{L}_{\mathrm{aux}}$ \Comment{\Cref{eq:full}}
\State Update $(\theta,\psi,\phi)$ via one joint backward pass
\Ensure Deploy $(\pi_\theta,R_\psi)$; discard $(p_\phi,T_\xi)$ at inference
\end{algorithmic}
\end{algorithm}

\section{Experiments}
\label{sec:exp}

\subsection{Experimental Setup}
\label{sec:setup}

\paragraph{Benchmarks and metrics.}
All policies are trained only on clean demonstrations of the 40 LIBERO tasks~\cite{libero} (Spatial, Object, Goal, and Long) and evaluated zero-shot on LIBERO-Plus~\cite{liberoplus} under camera-viewpoint, robot-initial-state, lighting, background, sensor-noise, and object-layout shifts.
We report clean success over 2,000 LIBERO rollouts (`Std.'), success pooled over the 8,493 non-language LIBERO-Plus variants (`Plus'), and their mean (`Avg.'); \cref{sec:supp-protocol} details the protocol and the excluded language variants.

\paragraph{Implementation details.}
\method-0.5M deploys 591,199 parameters, the 545,048-parameter MINERVA base policy~\cite{minerva} plus the 46,151-parameter refiner $R_\psi$, and \method-5M scales the backbone to 4.96M parameters.
Both train from scratch for 100k updates with $\lambda_{\mathrm{SID}}{=}10^{-3}$, $\beta_{\mathrm{var}}{=}\beta_{\mathrm{cov}}{=}0.1$, $\lambda_{\mathrm{act}}{=}0.1$, and $\lambda_{\mathrm{ref}}{=}2$; each \method-0.5M mini-batch draws 4 tasks $\times$ 32 windows, forming 8 task--camera strata of $n_g{=}32$ (full settings in \cref{sec:supp-protocol}).
As controls, we train schedule-matched MINERVA-0.5M/5M (scratch) baselines without teacher distillation, corruptions, \sid, or \sdar, alongside the official teacher-distilled MINERVA checkpoints.

\subsection{Comparison with State-of-the-Art Methods}
\label{sec:main}

\paragraph{Tiny policies rival billion-parameter VLAs.}
\Cref{tab:sota} answers the central question of \cref{sec:intro}.
Without web pretraining, \method-0.5M reaches 65.95\% Plus, above every unified VLA, including 7.50B OpenVLA-OFT$_m$ (65.57\%) and 3.30B $\pi_0$ (52.70\%), while running $211\times$ faster than OpenVLA at 4.28\,ms per step (\cref{sec:supp-eff}).
\method-5M ranks first among unified policies on Std., Plus, and Avg.\ (97.80\%, 66.88\%, 82.34\%) and, as one model, also surpasses RL-post-trained RIPT-VLA, which keeps four 7B suite-specific checkpoints, on all three metrics.
This robustness does not come from teacher distillation: on the same base architecture, progressive distillation lowers Plus from 40.55\% (scratch) to 36.45\%, and even the $8.3\times$ larger distilled MINERVA-5M reaches only 48.18\%.
Letting each clean view teach its corrupted copy, rather than imitating a larger teacher on clean scenes, is what lifts \method-0.5M to 65.95\% Plus at 96.45\% clean success.

\paragraph{Pixel-level corruption yields geometric robustness.}
The largest gains over MINERVA-0.5M (scratch) appear where appearance shortcuts dominate: lighting rises from 4.99\% to 88.97\%, and sensor noise reaches 85.13\%, the best of all 18 models.
Although $T_\xi$ alters only pixels, camera-viewpoint success also rises from 23.20\% to 48.59\%, and \method-0.5M leads every unified VLA on robot initial state (66.32\%) and object layout (72.07\%), consistent with actions that track object--gripper geometry (\cref{sec:qual}).
Only background replacement, which calls for scene priors absent from clean LIBERO, favors web-pretrained VLAs; over the other five categories (7,417 variants), \method-0.5M reaches 71.23\%, above unified OpenVLA-OFT$_m$ (61.89\%) and four-checkpoint OpenVLA-OFT (64.10\%).

\newpage
\subsection{Ablation Studies}
\label{sec:ablation}

\begin{figure}[!t]
\centering
\includegraphics[width=\linewidth]{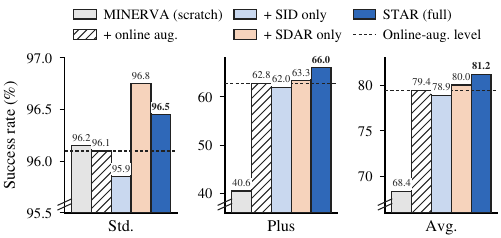}
\caption{\textbf{Necessity of \sid and \sdar (\method-0.5M).} Either module alone leaves Plus near the online-augmentation level (dashed line), and only their combination moves past it. Each panel has its own cropped $y$-axis.}
\label{fig:ablation-modules}
\end{figure}

Each ablation changes one factor of \method-0.5M (\cref{sec:setup}).

\paragraph{Necessity of \sid and \sdar.}
\Cref{fig:ablation-modules} starts from an equal-parameter control that trains on the same online corruptions but regresses $I^c$ and $I^n$ independently, the naive baseline of \cref{sec:intro}.
Online corruption lifts Plus from 40.55\% to 62.76\%, yet adding \sid alone (61.96\%) or \sdar alone (63.30\%) leaves Plus near this plateau.
\sid alone even trails the control slightly, since its invariant features still feed an unconstrained single-pass head, whereas \sdar alone gives the highest clean success (96.75\%) but little extra robustness.
Only their combination moves past it, reaching 65.95\% Plus and 81.20\% Avg.
Intra-group collapse and action drift are thus separate bottlenecks, and each caps robustness until both are removed.

\begin{table}[!t]
\caption{\textbf{Feature objective of \sid (\method-0.5M, \%).} Stratified variance--covariance regularization gives the best Plus and Avg. All rows keep \sdar and $\lambda_{\mathrm{SID}}{=}10^{-3}$.}
\label{tab:featureloss}

\centering\small
\setlength{\tabcolsep}{3.5pt}
\renewcommand{\arraystretch}{1.12}
\begin{tabularx}{\linewidth}{@{}>{\raggedright\arraybackslash}Xrrr@{}}
\toprule
Feature Objective & Std. & Plus & Avg. \\
\midrule
Cross-view MSE only & 96.55 & 62.49 & 79.52 \\
Stratified InfoNCE & \textbf{96.70} & 63.03 & 79.86 \\
\rowcolor{pairblue}\textbf{Stratified var.\ + cov.\ (\sid)} & 96.45 & \textbf{65.95} & \textbf{81.20} \\
\bottomrule
\end{tabularx}

\end{table}

\paragraph{Effect of the feature objective.}
\Cref{tab:featureloss} keeps \sdar fixed and replaces the stratified penalties of \sid with cross-view MSE alone ($\beta_{\mathrm{var}}{=}\beta_{\mathrm{cov}}{=}0$) or with InfoNCE at temperature $0.1$ whose negatives come from the same $(k,v)$ stratum.
\sid reaches 65.95\% Plus, ahead of InfoNCE (63.03\%) and MSE (62.49\%), with clean success within 96.45--96.70\% for all three.
Cross-view MSE can be lowered by shrinking the embeddings, and InfoNCE pushes apart nearby states of the same task, whereas within-stratum variance and covariance prevent collapse while preserving this continuous state geometry.

\begin{table}[!t]
\caption{\textbf{Residual spatial refinement (\method-0.5M, \%).} The 46K-parameter refiner $R_\psi$ improves all three metrics.}
\label{tab:stage}

\centering\small
\setlength{\tabcolsep}{3.0pt}
\renewcommand{\arraystretch}{1.12}
\begin{tabularx}{\linewidth}{@{}>{\raggedright\arraybackslash}Xrrr@{}}
\toprule
Action Head Design & Std. & Plus & Avg. \\
\midrule
Single-stage (pooled features) & 96.00 & 63.76 & 79.88 \\
\rowcolor{pairblue}\textbf{Two-stage refinement (\method)} & \textbf{96.45} & \textbf{65.95} & \textbf{81.20} \\
\bottomrule
\end{tabularx}

\end{table}

\paragraph{Effect of residual spatial refinement.}
\Cref{tab:stage} removes $R_\psi$ and decodes actions once from pooled features (545,048 parameters).
Querying the unpooled maps $F^u$ through $R_\psi$, at a cost of 46,151 parameters (8.47\% of the base policy), raises Std.\ from 96.00\% to 96.45\%, Plus from 63.76\% to 65.95\%, and Avg.\ from 79.88\% to 81.20\%.
The gain is far larger on perturbed scenes, so $R_\psi$ does not merely add capacity but recovers object--gripper geometry that pooling discards.

\begin{table}[!t]
\caption{\textbf{Effect of two-stage action distillation (\method-0.5M, \%).} Distillation raises Plus and Avg.\ at unchanged Std.}
\label{tab:actiondistill}

\centering\small
\setlength{\tabcolsep}{3.0pt}
\renewcommand{\arraystretch}{1.12}
\begin{tabularx}{\linewidth}{@{}>{\raggedright\arraybackslash}Xrrr@{}}
\toprule
Configuration & Std. & Plus & Avg. \\
\midrule
Without two-stage action distillation & \textbf{96.45} & 62.58 & 79.52 \\
\rowcolor{pairblue}\textbf{Full \method-0.5M} & \textbf{96.45} & \textbf{65.95} & \textbf{81.20} \\
\bottomrule
\end{tabularx}

\end{table}

\begin{figure*}[!t]
\centering
\includegraphics[width=0.86\textwidth]{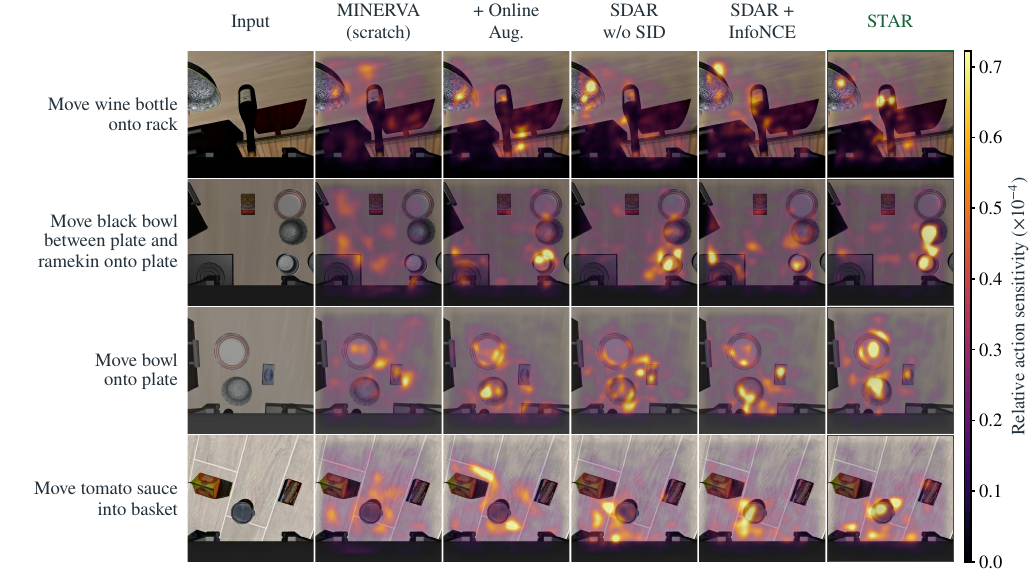}
\caption{\textbf{Matched-input Jacobian action sensitivity.} Brighter wrist-camera regions have a higher gradient norm $\|\partial \hat a_{1,0}/\partial I_{\mathrm{wrist}}\|$ (Gaussian-smoothed with $\sigma{=}4$, unit-mass normalized, shared color scale). Row~2 is a LIBERO-Plus lighting variant; the other rows use a fixed exposure shift.}
\label{fig:saliency}
\end{figure*}

\paragraph{Effect of two-stage action distillation.}
\Cref{tab:actiondistill} removes both action-distillation terms $\mathcal{L}_{\mathrm{act}}^{(0)}$ and $\mathcal{L}_{\mathrm{act}}^{(1)}$ from \method-0.5M.
Without them, Plus falls to 62.58\% and Avg.\ to 79.52\%, whereas the full model reaches 65.95\% and 81.20\% at the same 96.45\% clean success.
Since both variants still regress both views onto the demonstrations, two-stage distillation improves robustness at no cost in clean accuracy by stopping the corrupted prediction from drifting away from the clean one along directions of equal demonstration error.

\begin{table}[!t]
\caption{\textbf{Effect of gradient flow (\method-0.5M, \%).} Detaching the clean teacher at both stages gives higher Std., Plus, and Avg.\ than letting gradients flow into both predictions.}
\label{tab:detach}

\centering\small
\setlength{\tabcolsep}{3.0pt}
\renewcommand{\arraystretch}{1.12}
\begin{tabularx}{\linewidth}{@{}>{\raggedright\arraybackslash}Xrrr@{}}
\toprule
Teacher Gradient Mode & Std. & Plus & Avg. \\
\midrule
Both trainable (no $\sg$) & 96.30 & 64.22 & 80.26 \\
\rowcolor{pairblue}\textbf{Clean detached (\method)} & \textbf{96.45} & \textbf{65.95} & \textbf{81.20} \\
\bottomrule
\end{tabularx}

\end{table}

\begin{figure}[!t]
\centering
\includegraphics[width=\linewidth]{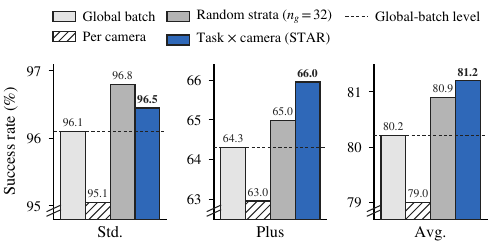}
\caption{\textbf{Effect of the stratification partition (\method-0.5M, \sdar fixed).} Task--camera strata give the best Plus and Avg. The dashed line marks the global batch; each panel has its own cropped $y$-axis.}
\label{fig:ablation-partition}
\end{figure}

\paragraph{Effect of gradient flow.}
\Cref{tab:detach} tests whether the clean teacher of $\mathcal{L}_{\mathrm{act}}^{(j)}$ should receive gradients, letting them flow at both stages through both predictions (Both trainable) or only through the corrupted one (Clean detached, \method).
Clean detached is better on every metric, reaching 96.45\% Std., 65.95\% Plus, and 81.20\% Avg., compared with 96.30\%, 64.22\%, and 80.26\% for Both trainable.
With bidirectional gradients, the corrupted view pulls the clean prediction toward the degraded one, which lowers clean success and weakens the privileged teacher; detaching the clean prediction keeps the teacher anchored to the demonstrations.

\paragraph{Effect of the stratification partition.}
Finally, \cref{fig:ablation-partition} computes the penalties of \cref{eq:groupvic} over four mini-batch partitions with \sdar fixed: the whole batch (ordinary VICReg), each camera, equal-sized random strata ($n_g{=}32$), and each task--camera pair.
Task--camera strata give the best Plus (65.95\%) and Avg.\ (81.20\%), ahead of the global batch (64.31\%) and per-camera groups (62.96\%).
Per-camera groups are weakest on all three metrics, since each still mixes all tasks and task identity keeps supplying variance.
Random strata of the same size reach 64.99\% Plus, so smaller groups help only partly; the remaining gain comes from holding task and camera fixed, which removes the between-group term that masks intra-group collapse in \cref{prop:decomp}.

\subsection{Qualitative Action-Sensitivity Analysis}
\label{sec:qual}

\Cref{fig:saliency} shows which pixels drive the first predicted action (before temporal ensembling) for five models fed identical wrist images.
\method concentrates sensitivity on task objects: the bottle in Row~1, the bowl and target ramekin under the LIBERO-Plus lighting shift in Row~2, and the grasped item and placement rim in Rows~3--4.
In contrast, MINERVA (scratch) and \sdar w/o \sid respond to the bright background lamp in Row~1, and online augmentation and InfoNCE spread sensitivity across clutter, table edges, and tabletop reflections.
\sid and \sdar thus move action sensitivity from lighting artifacts to task objects, matching the lighting and noise gains in \cref{tab:sota}.

\section{Conclusion}
\label{sec:conclusion}

\method turns each clean view into an online privileged teacher for its corrupted copy, combining task--camera \sid against intra-group collapse with \sdar over unpooled spatial tokens against action drift.
At 0.59M parameters and 4.28\,ms, \method-0.5M exceeds every unified 7B VLA we compare on LIBERO-Plus, and the 4.96M \method-5M reaches 97.80\% clean, 66.88\% perturbed, and 82.34\% average success, surpassing four-checkpoint RL-tuned RIPT-VLA.
Future work will add diverse background priors and extend privileged self-distillation to 3D viewpoint shifts.

\clearpage
{\small
\bibliographystyle{ieeenat_fullname}
\bibliography{main}
}

\clearpage
\setcounter{section}{0}\setcounter{table}{0}\setcounter{figure}{0}\setcounter{equation}{0}
\renewcommand{\thesection}{\Alph{section}}
\renewcommand{\thetable}{S\arabic{table}}\renewcommand{\thefigure}{S\arabic{figure}}\renewcommand{\theequation}{S\arabic{equation}}

\twocolumn[{\vspace*{10pt}\centering\Large\bfseries Appendix\par\vspace{34.24pt}}]
\section{Implementation and Evaluation Details}
\label{sec:supp-protocol}

\paragraph{Architecture.}
Action chunks have $H{=}16$ steps of $d_a{=}7$ dimensions, and proprioceptive states have 8 dimensions over two consecutive steps.
\method-0.5M uses a shared depthwise CNN encoder and a four-block MLP-Mixer action head~\cite{mlpmixer}, whereas \method-5M uses a standard CNN encoder and a DiT action head. Both encoders use task--camera FiLM conditioning and spatial softmax; pooled features across cameras and observation steps are fused with the encoded robot state to condition the action head.
For \method-0.5M, the encoder produces pooled features $f\in\mathbb{R}^{96}$ and spatial maps $F\in\mathbb{R}^{2\times160\times8\times8}$, giving $N_F{=}128$ visual tokens for the refiner.
Its refiner uses $d_r{=}64$ with 4 attention heads and a $64\!\to\!128\!\to\!64$ GELU FFN (46,151 parameters); the training-only projector maps $96\!\to\!128\!\to\!64$, so $d_z{=}64$ (20,672 parameters), and is discarded at inference.

\paragraph{Action loss.}
For predicted and target action chunks $\hat A$ and $A$, the masked, task-weighted $\ell_1$ loss is
\begin{equation}
\ell(\hat A,A)=\frac{\sum_{i,h,d}w_i M_{ih}\,|\hat A_{ihd}-A_{ihd}|}{d_a\sum_{i,h}M_{ih}},
\label{eq:l1}
\end{equation}
where $i$ indexes samples, $h$ horizon steps, and $d$ action dimensions. The mask $M_{ih}\in\{0,1\}$ excludes padded steps, and $w_i{=}3$ for Long-suite tasks ($1$ otherwise).

\paragraph{Optimization and corruption schedule.}
\method-0.5M trains with Adam ($\beta{=}(0.95,0.999)$, weight decay $10^{-6}$), peak learning rate $2{\times}10^{-4}$ with 500-step linear warm-up and cosine decay over 100k updates, gradient-norm clipping at $10$, and variance stability constant $\epsilon{=}10^{-4}$.
Both views share a $144^2\!\to\!128^2$ random crop; $T_\xi$ is applied to both cameras with probability $0.5$ and to one random camera otherwise, with rectangular occlusion covering up to $8\%$ of the image.
The ramp $r(t){=}\min(1,(t{+}1)/2000)$ scales both distillation weights and sets the corruption strength to $0.2{+}0.8r(t)$.
\method-5M uses batch size $64$, peak learning rate $10^{-4}$, and refiner residual scale $\alpha{=}10^{-3}$ ($\alpha{=}1$ for \method-0.5M) under identical loss weights.
For the feature-objective comparison, cross-view MSE and \sid both use alignment weight $1$, and stratified InfoNCE excludes same-trajectory negatives less than $1$\,s apart or with normalized proprioceptive-state $\ell_2$ distance below $0.15$.
Evaluation runs in FP32, with closed-loop execution as described in Appendix~\ref{sec:supp-inference}.

\paragraph{Evaluation protocol.}
LIBERO provides 1,693 clean demonstrations (273,465 frames) across the 40 tasks, and no LIBERO-Plus data is used for training.
The 8,493 non-language LIBERO-Plus variants comprise camera viewpoint (1,599), robot initial state (1,550), lighting (1,142), background (1,076), sensor noise (1,601), and object layout (1,525), each rolled out once; `Avg.' is the mean of Std.\ and Plus computed before rounding.
Standard LIBERO uses episode limits of 280/280/300/520 steps for the Spatial/Object/Goal/Long suites (50 episodes per task, 2,000 in total), and LIBERO-Plus uses 220/280/300/520 (one episode per variant across 10,030 variants).
For external multi-category references, `Plus' weights the published category rates by exact variant counts~\cite{liberoplus,spikevla}.
Because task-ID policies map every paraphrase of task $k$ to the same task embedding, the 1,537 Language variants measure closed-loop rollout consistency rather than language generalization: teacher-distilled MINERVA-0.5M, MINERVA-0.5M (scratch), and \method-0.5M score 97.92\%, 91.93\%, and 90.70\% (1,394/1,537), and teacher-distilled MINERVA-5M, MINERVA-5M (scratch), and \method-5M score 93.95\%, 100.00\%, and 96.88\% (1,489/1,537), compared with 23.00\%--81.00\% for text-conditioned VLAs~\cite{liberoplus}.
We therefore exclude Language from `Plus', so that text-conditioned VLAs are not penalized for paraphrases and task-ID policies are not credited for invariance to text they never read.

\section{Single-Pass Inference}
\label{sec:supp-inference}

\paragraph{Deployed components.}
All training-only components are removed at deployment: the corruption operator $T_\xi$, the corrupted forward branch, the projector $p_\phi$ (20,672 parameters), and the task--camera stratum statistics of \sid.
The deployed \method-0.5M therefore consists of the MINERVA base policy $\pi_\theta$ (545,048 parameters) and the refiner $R_\psi$ (46,151 parameters), 591,199 parameters in total, so $R_\psi$ is the only addition to the base policy.
\sid and both action-distillation terms act only through the training loss and add no parameters or computation at test time.

\paragraph{Forward pass.}
At each control step, the policy receives the agent-view and wrist-camera images $I$ of the two most recent steps, the stacked proprioceptive state $s$, and the task index $k$, which the base policy already consumes through FiLM conditioning; no camera or task annotation beyond these inputs is needed.
For \method-0.5M, one pass through $E_\theta$ yields both the pooled features $f\in\mathbb{R}^{96}$ and the latest-step spatial maps $F\in\mathbb{R}^{2\times160\times8\times8}$, so the refiner reuses encoder activations instead of running a second visual pass.
The MLP-Mixer head decodes the preliminary chunk $\hat A_0\in\mathbb{R}^{16\times7}$, and $R_\psi$ lets its 16 action tokens cross-attend to the $N_F{=}128$ visual tokens of $F$ to output the refined chunk $\hat A_1=\hat A_0+\alpha R_\psi(\hat A_0,F)$, with $\alpha{=}1$ for \method-0.5M and $\alpha{=}10^{-3}$ for \method-5M.
No language model, text encoder, or test-time optimization is involved.

\paragraph{Closed-loop execution.}
The policy replans at every control step and executes only one action.
Because consecutive chunks overlap, each step receives up to $H{=}16$ predictions for the current action, which are combined by the exponentially weighted temporal ensembling of~\cite{act} with coefficient $0.01$.
Only the refined chunk $\hat A_1$ enters the ensemble; $\hat A_0$ serves as the query of $R_\psi$ and is not executed.
The whole procedure costs one encoder pass, one head pass, and one cross-attention block per step, measured in Appendix~\ref{sec:supp-eff}.

\FloatBarrier
\section{Deployment Efficiency}
\label{sec:supp-eff}

\begin{table}[!htbp]
\caption{\textbf{Deployment efficiency of OpenVLA~\cite{openvla}, $\pi_0$~\cite{pi0}, and \method-0.5M on an RTX A6000 (FP32, batch 1).} Latency is the mean over 200 timed passes ($\pm1.18$\,ms std.\ for \method-0.5M). The profiled $\pi_0$ runtime loads 3.50B resident parameters including an unused output head. We report its 3.30B active parameters.}
\label{tab:eff}

\centering\small
\setlength{\tabcolsep}{4.5pt}
\renewcommand{\arraystretch}{1.12}
\begin{tabular*}{\linewidth}{@{\extracolsep{\fill}}lrrrrr@{}}
\toprule
Model & Params & Latency & Speed$\uparrow$ & VRAM & GFLOPs \\
 & & (ms) & & (GB) & \\
\midrule
OpenVLA & 7.54B & 903.68 & $1.0\times$ & 31.32 & 4{,}390.24 \\
$\pi_0$ & 3.30B & 620.86 & $1.5\times$ & 14.90 & 4{,}379.09 \\
\rowcolor{pairblue}\textbf{\method-0.5M} & \textbf{0.59M} & \textbf{4.28} & $\mathbf{211\times}$ & \textbf{0.38} & \textbf{0.41} \\
\bottomrule
\end{tabular*}

\end{table}

\Cref{tab:eff} benchmarks the inference cost of \method-0.5M, including the deployed spatial refiner, against OpenVLA and $\pi_0$.
Latency measures wall-clock time from GPU-resident native image and state tensors to the returned 7-D CPU action over 20 warm-up and 200 timed steps, excluding simulator stepping and image preprocessing; VRAM records peak process memory including the CUDA context and KV/activation caches; FLOPs count forward multiply-adds ($1\text{ MAC}=2\text{ FLOPs}$) over native camera views and action horizons.
\method-0.5M runs in $4.28\pm1.18$\,ms with 0.384\,GB VRAM and 0.409\,GFLOPs, i.e., $211\times$ and $145\times$ lower latency, $81.6\times$ and $38.8\times$ lower VRAM, and over $10{,}700\times$ fewer FLOPs than OpenVLA and $\pi_0$.
The mean GPU latency corresponds to over 200 isolated inference calls per second. The refiner adds 46,151 parameters (8.47\% of the base policy).

\section{Real-Robot Deployment}
\label{sec:real-v3}
\paragraph{Closed-loop control on CPU.}
\textbf{Ten of 11 recorded conditions ran at 20.0\,Hz} with CPU-only inference on an Intel Core i7-14700K using two PyTorch threads. Across 4,169 policy calls, per-condition median latency was \textbf{14.3--15.4\,ms} and P95 was 16.2--17.4\,ms. The policy replans on every call and applies temporal ensembling.

\paragraph{Task and adaptation.}
A six-DoF Alicia-D arm with a 50\,mm parallel gripper picks up a black bowl and places it on a plate. Observations come from a Logitech C920 external camera and a RealSense D405 wrist camera. The policy receives $256^2$ RGB images from both cameras, resizes them to $144^2$, and takes a $128^2$ center crop at inference.

We fine-tune a LIBERO-trained \method-0.5M checkpoint on real-robot tasks and use the same checkpoint for every rollout shown.

\paragraph{Perturbation coverage.}
Each selected rollout changes one test condition. \Cref{fig:real-core-a,fig:real-core-b,fig:real-add-a,fig:real-add-b} show the nominal rollout and ten variations for bowl placement. The video at \url{https://hnu-zlab.github.io/STAR/} shows the nominal rollout and nine variations with dual-camera footage. The reduced-room-light sequence is shown in \cref{fig:real-core-b}. The sequences illustrate how the same adapted policy handles changes in scene geometry, robot initialization, and camera observations.\vphantom{y}

\begingroup
\centering\small
\setlength{\tabcolsep}{4pt}
\renewcommand{\arraystretch}{1.06}
\begin{tabular*}{\linewidth}{@{\extracolsep{\fill}}lrrrrl@{}}
\toprule
Condition & Calls & Median & P95 & Rate & Fig. \\
 & & (ms) & (ms) & (Hz) & \\
\midrule
Nominal & 261 & 14.3 & 16.2 & 20.0 & \ref{fig:real-core-a} \\
Distractor layout & 145 & 14.6 & 16.8 & 20.0 & \ref{fig:real-core-a} \\
External viewpoint & 421 & 15.0 & 16.8 & 20.0 & \ref{fig:real-core-a} \\
Robot start state & 242 & 14.8 & 16.9 & 20.0 & \ref{fig:real-core-a} \\
\midrule
Reduced room light & 564 & 14.8 & 17.0 & 20.0 & \ref{fig:real-core-b} \\
Changed work mat & 359 & 14.8 & 17.3 & 20.0 & \ref{fig:real-core-b} \\
Dual-view sensor noise & 564 & 14.5 & 17.4 & 15.0 & \ref{fig:real-core-b} \\
\midrule
Target shift & 269 & 14.6 & 16.8 & 20.0 & \ref{fig:real-add-a} \\
Physical occlusion & 564 & 14.9 & 16.9 & 20.0 & \ref{fig:real-add-a} \\
Manual low exposure & 216 & 15.4 & 17.4 & 20.0 & \ref{fig:real-add-b} \\
Low native resolution & 564 & 15.3 & 16.8 & 20.0 & \ref{fig:real-add-b} \\
\bottomrule
\end{tabular*}
\captionsetup{hypcap=false}
\captionof{table}{\textbf{CPU timing during the selected rollouts.} Statistics use all completed policy calls within each displayed capture interval. Rate is measured between policy-action events. The sensor-noise condition includes online noise injection and per-step input logging.}
\label{tab:real-cpu-v3}
\par
\endgroup

\paragraph{Timing scope.}
Policy-call latency includes RGB tensor conversion, model preprocessing, prediction with ensembling, and action postprocessing. Camera acquisition, state reads, noise injection, logging, inverse kinematics, and command dispatch are outside this timer. The observed update rate includes between-call overhead. \Cref{tab:real-cpu-v3} reports the rollout timing.

\clearpage
\onecolumn

\noindent\begin{minipage}{\textwidth}
\centering
\includegraphics[width=0.97\textwidth]{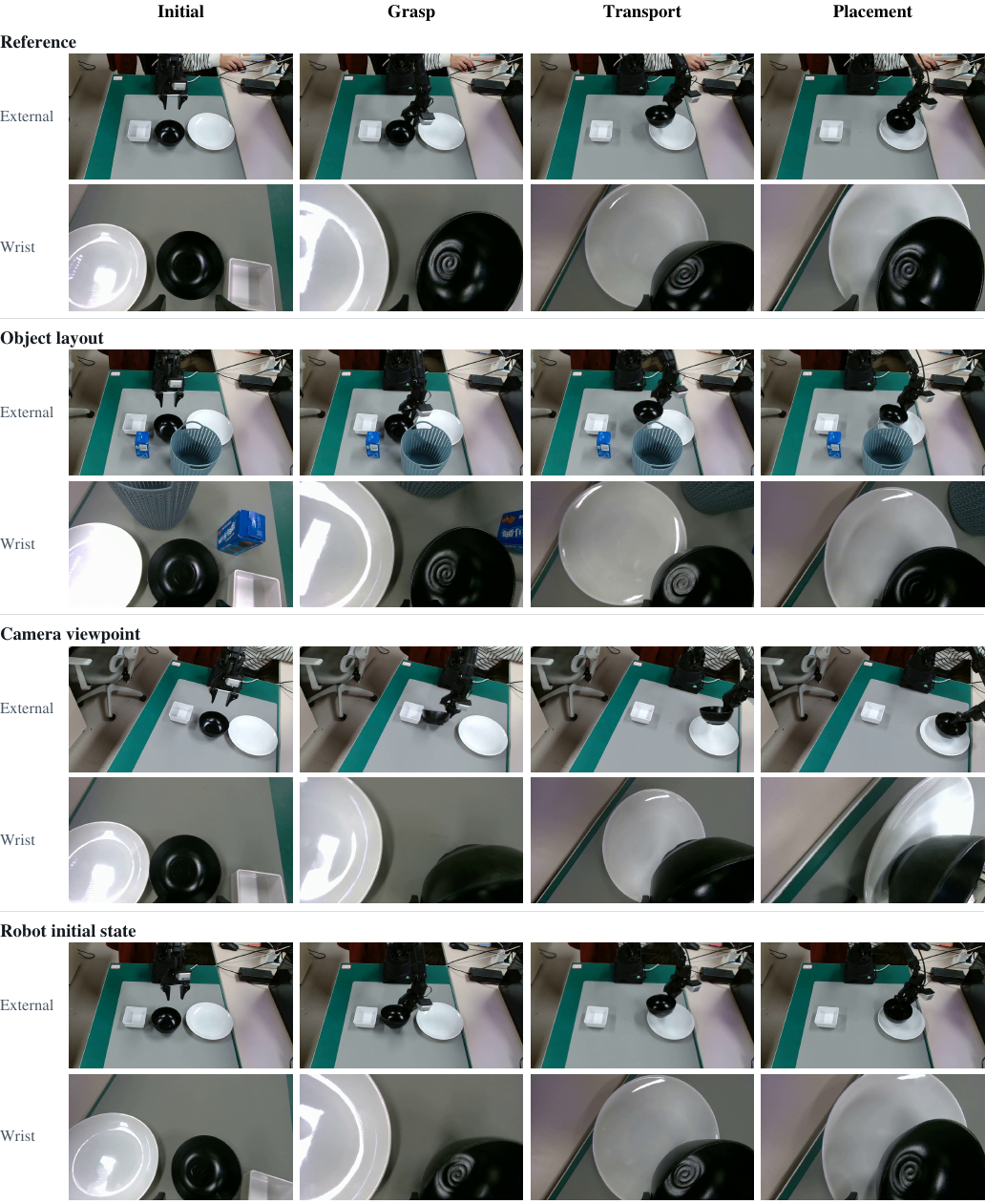}
\captionsetup{hypcap=false}
\captionof{figure}{\textbf{Bowl placement under layout, viewpoint, and start-state shifts.} The nominal sequence is followed by rollouts with a basket and carton added to the workspace, a rotated external camera, and a $+5^\circ$ offset in the first joint's preparation target. The external and wrist views show the same four stages in each sequence.}
\label{fig:real-core-a}
\end{minipage}
\clearpage
\noindent\begin{minipage}{\textwidth}
\centering
\includegraphics[width=\textwidth]{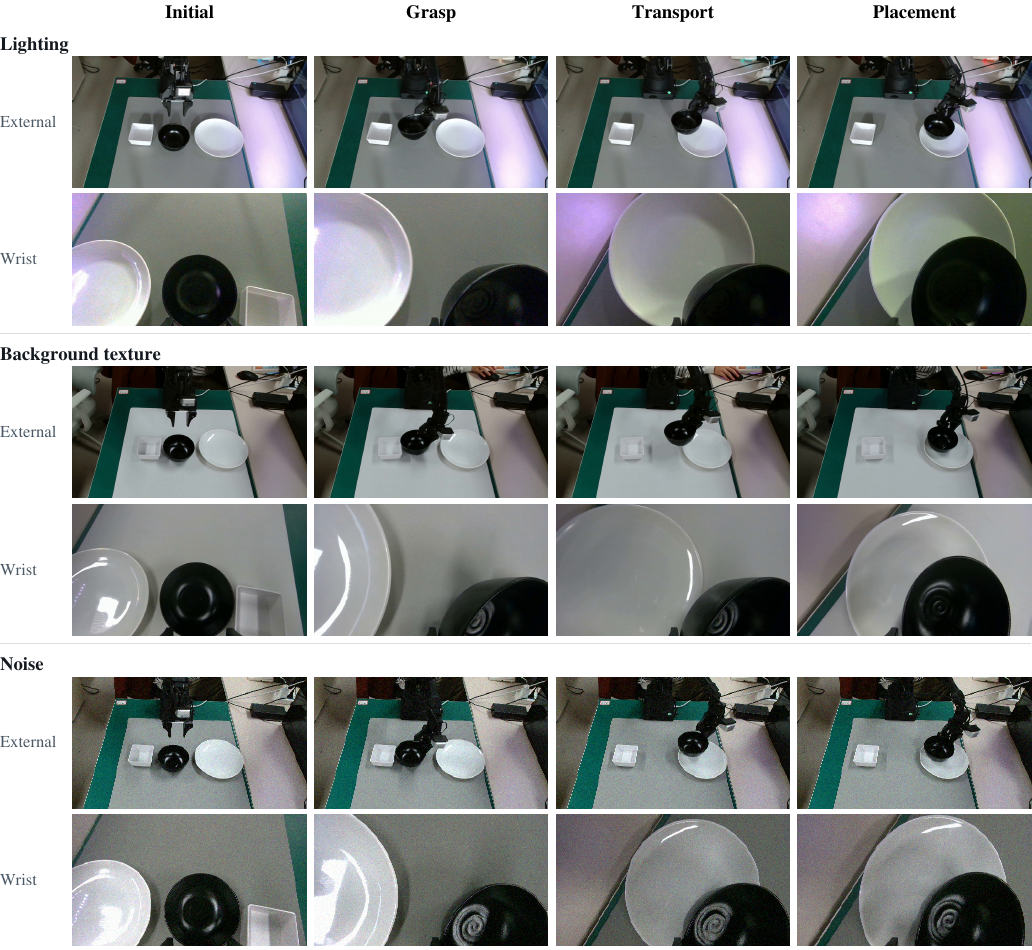}
\captionsetup{hypcap=false}
\captionof{figure}{\textbf{Bowl placement under three appearance shifts.} Reduced room lighting preserves the cameras' nominal automatic exposure settings. A separate rollout changes the work-mat texture. For sensor noise, independent Gaussian noise ($\sigma=10/255$ in normalized RGB) is applied to each $256^2$ camera image before each policy call.}
\label{fig:real-core-b}
\end{minipage}
\clearpage
\noindent\begin{minipage}{\textwidth}
\centering
\includegraphics[width=0.96\textwidth]{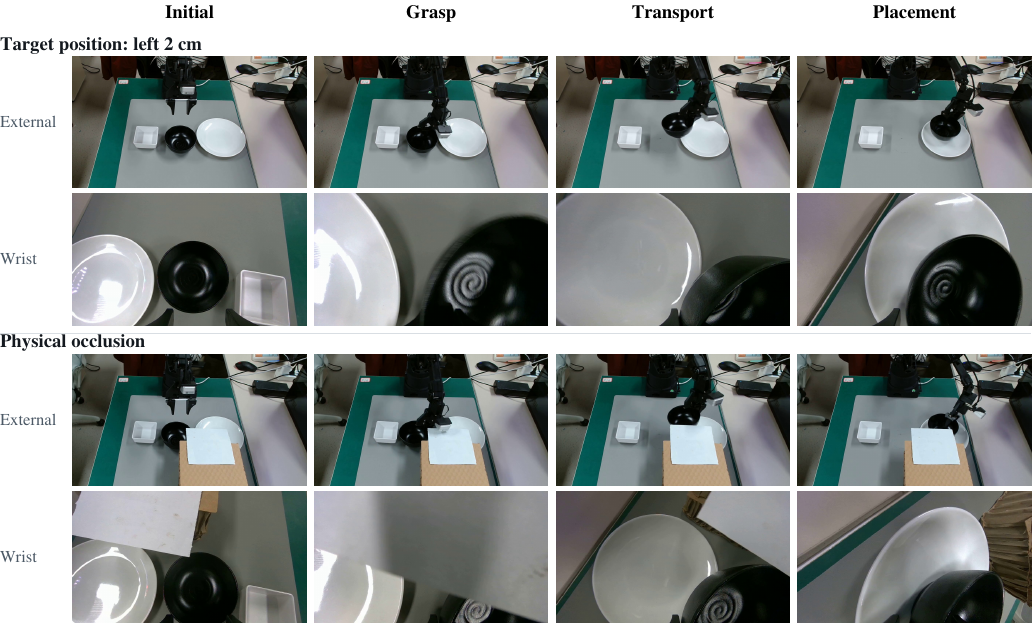}
\captionsetup{hypcap=false}
\captionof{figure}{\textbf{Placement after target displacement and under physical occlusion.} In the first sequence the bowl starts about 2\,cm left of its nominal position. In the second, a fixed cardboard-and-paper occluder partially obstructs the scene while the bowl is picked up and placed.}
\label{fig:real-add-a}
\par\vspace{6pt}
\includegraphics[width=0.96\textwidth]{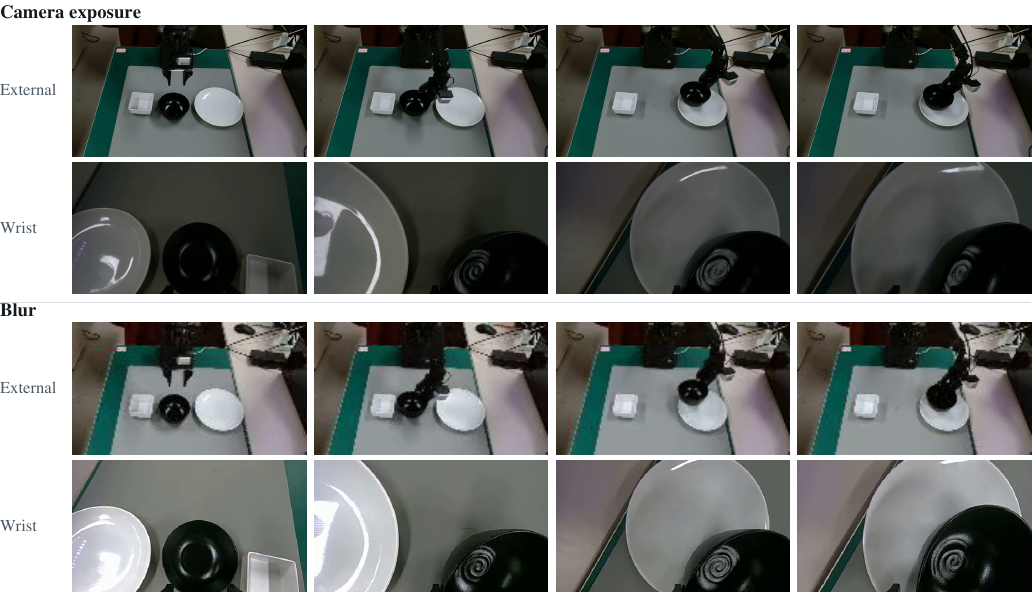}
\captionsetup{hypcap=false}
\captionof{figure}{\textbf{Placement under low exposure and low native resolution.} The first sequence shows the bowl through its release onto the plate with manual 7.8\,ms exposure in both views. The second uses native capture at $160{\times}90$ (external) and $424{\times}240$ (wrist) at 30\,FPS, followed by the same policy preprocessing.}
\label{fig:real-add-b}
\end{minipage}

\end{document}